\PassOptionsToPackage{table}{xcolor}
\documentclass{article} %
\usepackage{preprint,times}

\usepackage{amsmath,amsfonts,bm}

\def\eqref#1{equation~\ref{#1}}

\def\1{\bm{1}}

\DeclareMathAlphabet{\mathsfit}{\encodingdefault}{\sfdefault}{m}{sl}
\SetMathAlphabet{\mathsfit}{bold}{\encodingdefault}{\sfdefault}{bx}{n}

\usepackage{hyperref}
\usepackage{url}
\usepackage{graphicx}
\usepackage{caption}
\usepackage{subcaption}
\usepackage[table]{xcolor}
\usepackage{enumitem}
\usepackage{wrapfig}

\title{CEFFYL: Modelling Deformable Object Shape for Improved Point Tracking}

\author{Rhodri Guerrier$^\clubsuit$ \quad Ahmad DarKhalil$^\clubsuit$ \quad Adam W. Harley$^\spadesuit$ $\quad$ Dima Damen$^\clubsuit$ \\
$^\clubsuit$University of Bristol \quad \quad
$^\spadesuit$Meta Reality Labs Research\\
\quad \quad \quad \quad \quad \quad \url{https://rhodriguerrier.github.io/CEFFYL}
}

\preprintfinalcopy %
\begin{document}

\maketitle

\vspace{-6pt}
\begin{abstract}
\vspace{-6pt}
Point tracking algorithms have consistently struggled with long-term and complex motion of objects. We introduce CEFFYL, a shape modelling method that utilises \textbf{C}anonical shape \textbf{E}mbeddings and \textbf{F}eature \textbf{F}iltering to \textbf{Y}ield \textbf{L}ong-term point tracks. Specifically, we model the amodal representation of each pixel as a set of points on the rest pose of the object category. Once this mapping is established, correspondence and point tracking is estimated from this shared canonical space. 
We additionally learn a richer descriptor feature for local correspondences within the canonical space. 
We train CEFFYL on synthetic data of horses, particularly difficult objects to track due to their deformable nature and complex leg motion at speed. CEFFYL outperforms state-of-the-art point tracker AllTracker by $9.1$ and $15.2$ points on Horse10 and long Showground videos, respectively. We also outperform the single-frame DualPM shape model, the most recent work of this type, increasing performance by $9.9$ and $8.1$ points on the same metrics.
We demonstrate generality to additional categories by training dog and cat models, with comparable gains ($13.4$ and $15.6$ points respectively over AllTracker).

\end{abstract}
\begin{figure}[!htbp]
    \centering
    \vspace*{-3pt}
    \includegraphics[width=\linewidth]{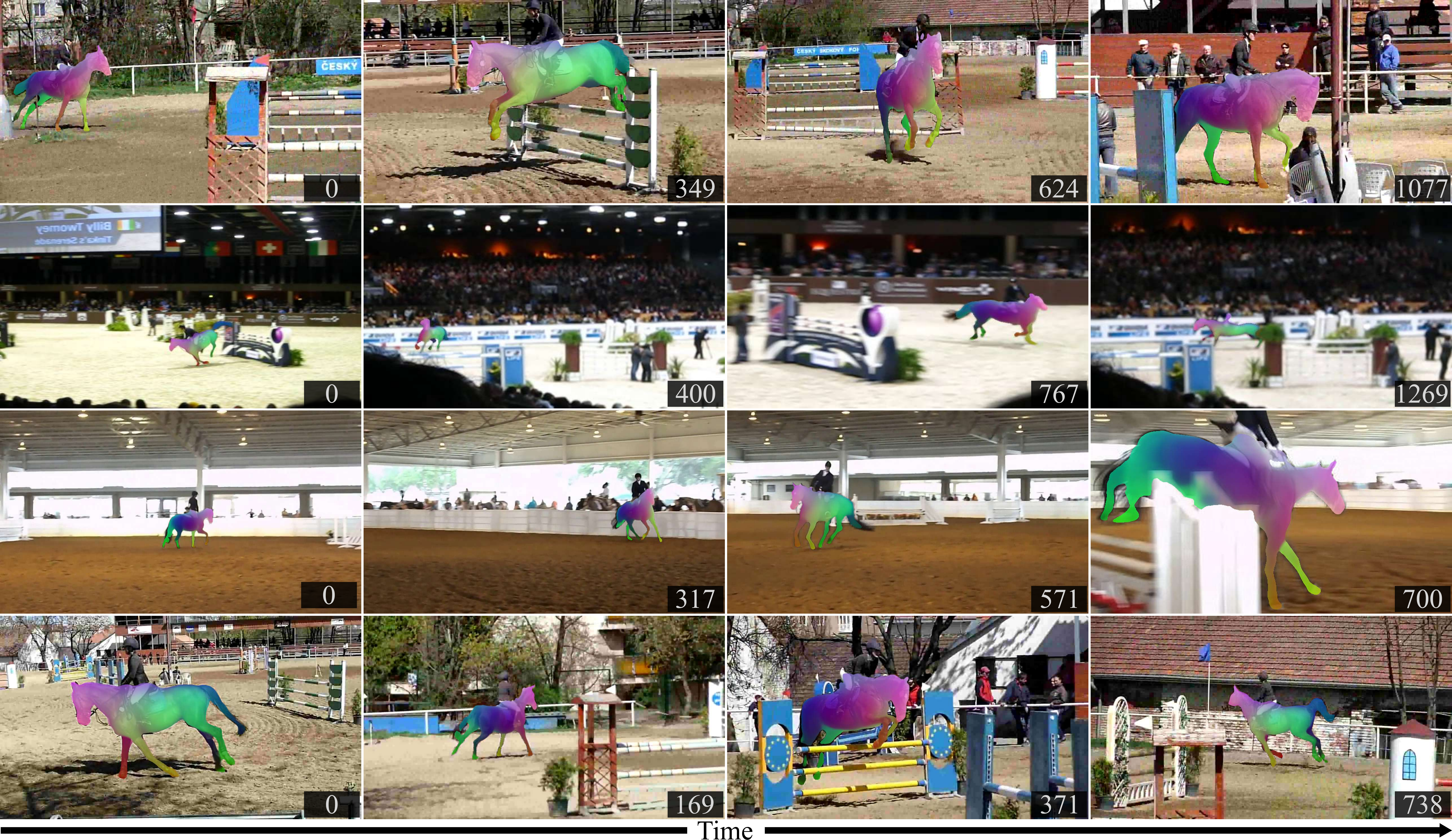}
    \vspace*{-18pt}
    \caption{CEFFYL maps each pixel of the horse to a canonical shape, along with predictions for self-occluded pixels via an amodal pointmap representation. We show four examples from `Showground' benchmark - dense correspondence is robust over long time and large pose variations.}
    \vspace*{-12pt}
    \label{fig:main}
\end{figure}

\section{Introduction}
The ability to track arbitrary points across the frames of a video has garnered a lot of attention in recent years. Countless methods have been explored, including independent tracking \citep{harley2022particle, zheng2023pointodyssey}, joint tracking \citep{karaev2024cotracker}, pseudo-label training \citep{doersch2024bootstap, Karaev_2025_ICCV}, all-pixel deformations \citep{harley2025alltracker}, tracking with 3D priors \citep{xiao2024spatialtracker, ngo2025delta} and test-time optimisation of features on the target video \citep{tumanyan2024dino}. However, these prior works are built upon a straight-forward principle: a query point allows for the extraction of a query feature, a cost volume is constructed contrasting this query feature and the features of one or more target frames and then the position is regressed by a trained network. These methods do not seek to model or understand the objects that the points lie on or are a part of. Instead, they rely on the strength of the features themselves. Despite strong generalisation capabilities on a number of popular benchmarks \citep{doersch2022tap, vecerik2024robotap}, these methods are known to struggle to maintain robust performance for long-term and complex motion \citep{zheng2023pointodyssey, guerrier2026pointst3r, doersch2022tap, xiao2024spatialtracker}.

In contrast, recent developments in object, scene and motion modelling open a potentially new avenue for tackling these perennial problems of long-term point tracking. Although powerful optimisation-based methods have been the norm for many years \citep{agarwal2011building, schonberger2016structure, mur2015orb, engel2014lsd}, more recent deep-learning approaches have focused the task of modelling shape on solutions that rely on large, feed-forward models \citep{wang2024dust3r, mast3r_eccv24, wang2025vggt, Wang_2026_CVPR}. The common output format used by these models is the pointmap. This is a representation that maps every pixel to a coordinate in a 3D space. %

Instead of attempting \textit{general point tracking}, we instead train a \textit{specialised shape model for an object category}, which allows us to track points on instances of that category robustly and for very long.
Specifically, we propose to re-formulate point tracking as a task of modelling an object's canonical amodal shape. Once the shape can be understood consistently across frames, correspondence and stable long-term point tracking can be estimated. To be specific, we introduce a novel framework named CEFFYL\footnote{Ceffyl is Welsh for ``horse" (pronounced keff-ill), as our main training and evaluations are for this animal.}, which stands for \textbf{C}anonical shape \textbf{E}mbeddings and \textbf{F}eature \textbf{F}iltering to \textbf{Y}ield \textbf{L}ong-term point tracks. Our work is inspired by the work of~\cite{Kaye_2025_CVPR}, which highlights the efficacy of modelling objects with amodal pointmaps and our prior work \cite{guerrier2026pointst3r}, which makes a case for tracking via point-to-point correspondence matching. CEFFYL is a spatio-temporal transformer-based network that takes as input two object-centric frames: a query and a target. The model then returns a set of amodal pointmaps, mapping every query and target pixel to a shared canonical space whilst also capturing the self-occluded regions of the object. This representation then accommodates object-centric point tracking through nearest-neighbour search. 
Our contributions are as follows:

\begin{enumerate}[leftmargin=*, noitemsep, topsep=0pt]
  \item We re-formulate object-centric point tracking as a task of modelling the canonical shape, whereby correspondence is estimated through neighbourhood search within this representation.
  \item We introduce CEFFYL, a transformer-based network that models the amodal mapping of object pixels to a shared canonical space facilitating correspondence and long-term tracking.
  \item We showcase that learning rich descriptor features per amodal pixel improves downstream tracking performance through local refinement.
  \item We provide and publicly release a new point tracking benchmark of 30 particularly long videos for challenging horse, dog and cat motions, which we call ``Showground".
\end{enumerate}

\section{Related Works}
\noindent \textbf{Optical Flow \& Point Tracking.} Early optical flow approaches were optimisation based \citep{horn1981determining, lucas1981iterative}, whereas modern approaches rely on deep learning, combining learnt features with iterative refinement. This paradigm was popularised by RAFT \citep{teed2020raft}, which builds feature cost volumes before performing iterative refinement. Subsequent works improve performance through better initialisation and uncertainty modelling~\citep{wang2024sea}, transformer-based approaches~\citep{huang2022flowformer, shi2023flowformer++}, and strong vision priors from foundation models~\citep{zhang2026megaflow}. Cost volumes and iterative refinement have also been introduced to point tracking~\citep{harley2022particle}. Recent works have demonstrated improvements through joint tracking of queries \citep{karaev2024cotracker, Karaev_2025_ICCV}, pseudo-labelling of real data for fine-tuning \citep{Karaev_2025_ICCV, doersch2024bootstap} and tracking with 3D priors \citep{xiao2024spatialtracker, ngo2025delta}. More recently, AllTracker~\citep{harley2025alltracker} achieved state-of-the-art performance by unifying optical flow and point tracking to predict all-pixel, multi-frame trajectories.. Both modern optical flow and point tracking methods rely on large amounts of synthetic training data for supervision \citep[e.g.][]{greff2022kubric, zheng2023pointodyssey, wang2020tartanair, mehl2023spring}. This is because labelling points and flow in real videos is difficult and time-consuming, and the real data that does exist is narrow in domain: KITTI \citep{geiger2013vision}, for instance, provides semi-dense ground truth for rigid street scenes, leaving deformable motion unlabelled. However, a number of human-annotated real-world point tracking benchmarks have helped confirm the efficacy of the models \citep{doersch2022tap, vecerik2024robotap, darkhalil2025egopoints, mathis2021pretraining}.

\noindent \textbf{Promptable Video Object Segmentation.} Segmenting an object throughout a video is another form of tracking, at the level of regions rather than points. Earlier successful models focused on caching features from previous frame masks to inform new predictions \citep{oh2019video, cheng2021rethinking}, improving multi-object segmentation with transformers \citep{yang2021associating} and compressing past frames into a compact, multi-store memory for long-term propagation \citep{cheng2022xmem}. The SAM2 \citep{ravi2025sam} and SAM3 \citep{carion2025sam} video models extended the possible prompt inputs to points, bounding boxes and text, creating foundation video object segmentation models, capable of reliably segmenting and tracking arbitrary objects over long video lengths.

\noindent \textbf{Pixel-Level Correspondence.} Similar to our work, pixel-level correspondence is concerned with the pixel matches between two images. Early works utilise multi-scale CNN features, transformer architectures and matching refinements \citep{min2019hyperpixel, liu2020semantic, cho2022cats++}. More recently, features learnt by self-supervised foundation models \citep{oquab2024dinov2} and Stable Diffusion models \citep{zhang2023tale} have been shown to exhibit strong correspondence understanding. This has led to more performant correspondence models that train aggregation networks on top of fused SD-DINO~\citep{zhang2023tale} features \citep{zhang2024telling}, adapters on frozen DINOv2~\citep{oquab2024dinov2} backbones \citep{cuttano2026marco} and test-time optimisation refinement models on top of DINOv2 features \citep{tumanyan2024dino}.

\noindent \textbf{Feed-forward 3D/4D Reconstruction for Scenes and Objects.} Modern feed-forward 3D reconstruction models trained on large datasets have shown impressive capabilities in representing static scenes~\citep{wang2025vggt, Wang_2026_CVPR, mast3r_eccv24, wang2024dust3r}. 
These have been extended to dynamic reconstruction, such as joint temporal transformations and single-frame reconstructions \citep{st4rtrack2025, sucar2025dynamic, Sucar_2026_CVPR}, aggregation of frames with internal states \citep{wang2025continuous, guedon2026surflo} and explicit motion estimation \citep{jiang2026omnix, luo20264rc}. These methods share the pointmap representation popularised by DUSt3R~\citep{wang2024dust3r}. However, this representation does not fully capture the extent of unseen geometry, which limits object modelling. 
Earlier object-centric models focus on regressing each pixel to a single pre-defined template mesh per class \citep{guler2018densepose, neverova2020continuous, kulkarni2019canonical, kulkarni2020articulation} or test-time surface recovery using optimisation \citep{yang2021viser, yang2021lasr, yang2022banmo}. Prior works have also shown that mesh shape and pose are learnable from large collections of data \citep{wu2023magicpony, jakab2024farm3d, li2024learning}. More recent works extend this to recover amodal object geometry, whereby self-occluded pixels are also predicted \citep{wu2025amodal3r, Kaye_2025_CVPR}. Specifically, DualPM~\citep{Kaye_2025_CVPR} maps each pixel to both a posed and a canonical space, modelling deformation as well as correspondence. However, none of these works look at multi-frame processing.

Our work builds on shape modelling, utilising it for long-term pixel-level correspondence. By modelling an object's shape, we not only achieve long-term tracking but can also accurately track occluded parts of the object in every frame. We describe our method next.

\section{Method}
Our method takes two images as input and maps the position of each pixel on an object to a shared amodally-complete canonical shape. Once this mapping has been made, rough correspondence is achieved through nearest-neighbour search. We explain the amodal pointmap in Section~\ref{sec:amodal_pointmaps}, the shared canonical space in Section~\ref{sec:shared_canon_space} and how to extract point tracks from this space in Section~\ref{sec:canonical_tracking}. Our architecture and training losses are then explained in Section~\ref{sec:architecture}.

\subsection{Preliminaries: Amodal Pointmaps}
\label{sec:amodal_pointmaps}
The amodal pointmap, as introduced in \cite{Kaye_2025_CVPR}, is an extension of the earlier pointmap representation used in many recent 3D and 4D reconstruction works \citep{wang2024dust3r, mast3r_eccv24, wang2025vggt}. Whereas a pointmap $Y \in \mathbb{R}^{H \times W \times 3}$ provides a mapping between each image pixel and a 3D point, an amodal pointmap seeks to also represent the self-occluded points that make up the unseen part of the object or scene in question. More formally, an amodal pointmap $X \in \mathbb{R}^{H \times W \times A \times 3}$ stores every point at which the pixel's ray intersects with the surface of the object. $A$ is the number of amodal layers, which can be tuned to whatever is reasonable for the object in question, and is an even number, as every entry into the object's mesh must have an exit. This is a particularly powerful representation, as it leverages the convenience of the image grid while also allowing for a complete representation of the object's 3D shape. Some points in the image may intersect with the object less than $A$ times or not at all. For this reason, many cells of $X$ are empty. We therefore pair $X$ with a binary occupancy map $O \in \{0,1\}^{H \times W \times A}$, as in \cite{Kaye_2025_CVPR}, that marks, for each pixel, which layers have a valid intersection.

\subsection{Shared Canonical Space}
\label{sec:shared_canon_space}
Given a collection of $S$ images $I \in \mathbb{R}^{S \times H \times W \times 3}$ depicting an object in different poses or articulations, the \textit{canonical shape} is the representation of this object in a single, standardised pose. In line with prior work, we choose the neutral (or rest) pose as canonical. We learn a mapping from images to this space $G(I^{i}) \rightarrow X \in \mathbb{R}^{H \times W \times A \times 3}$, where $X$ is an amodal pointmap. Unlike~\cite{Kaye_2025_CVPR}, where this mapping is learnt from a single image, in our work, we propose to train this mapping from a pair of frames (a ``query'' and a ``target'') to a shared canonical space. This joint formulation offers two key advantages. Firstly, observing the object from two distinct viewpoints better constrains its overall 3D shape, recovering structural geometry that is inherently ambiguous in a single-frame projection. Secondly, it directly facilitates point tracking by resolving occlusion ambiguities: the query frame acts as a visual anchor, safeguarding the context and facilitating robust correspondence even when those points become occluded in the target frame. Specifically, $G(I^Q, I^T) \rightarrow X^Q,X^T \in \mathbb{R}^{H \times W \times A \times 3}$ jointly maps the query ($I^Q$) and target ($I^T$) to a pair of amodal pointmaps in the shared canonical space. We estimate point tracks from this space next.

\subsection{Point Tracking in the Canonical Space}
\label{sec:canonical_tracking}
Given two images, $I^{Q}, I^{T} \in \mathbb{R}^{H \times W \times 3}$ and their respective amodal pointmaps $X^{Q}, X^{T} \in \mathbb{R}^{H \times W \times A \times 3}$, we can perform a correspondence task using nearest-neighbour search. Specifically, given a query pixel coordinate $p^{Q} \in \mathbb{R}^{2}$ in $I^{Q}$, its canonical point is $x^{Q} = X^{Q}[p^{Q}, 0] \in \mathbb{R}^{3}$, taken from the zeroth amodal layer, representing the visible surface. We find the closest point to $x^{Q}$ in the target frame's amodal pointmap, searching over all of the target frame's pixel coordinates and amodal layers where the predicted occupancy $O^T$ is above some threshold $\gamma$:
\begin{equation}
(p^{T}, a^{T}) = \mathop{\mathrm{arg\,min}}_{(p,\,a)\;:\;O^{T}[p,a] > \gamma} \big\| x^{Q} - X^{T}[p, a] \big\|_{2}
\label{eq:nn_search}
\end{equation}
This gives the coordinate $p^{T}$ locating the query in the target frame, and the amodal layer $a^{T}$ at which it is found. If $a^{T} > 0$, the point is believed to be occluded in the target frame. To estimate a trajectory of the point, we find $p^T$ for all frames $T$ in the sequence, by independently pairing the query frame with each other frame (i.e., $T-1$ forward passes and searches).

\noindent \textbf{Local refinement.} Nearest-neighbour in the 3D canonical space can sometimes yield locally noisy correspondences. To mitigate this, rather than strictly selecting the closest point, we retrieve the $K$ nearest neighbours in the canonical space, and find the point in this neighbourhood with the highest
cosine similarity to the query, using learned high-dimensional descriptors, detailed next. %

\begin{figure}[t]
    \centering    \includegraphics[width=\linewidth]{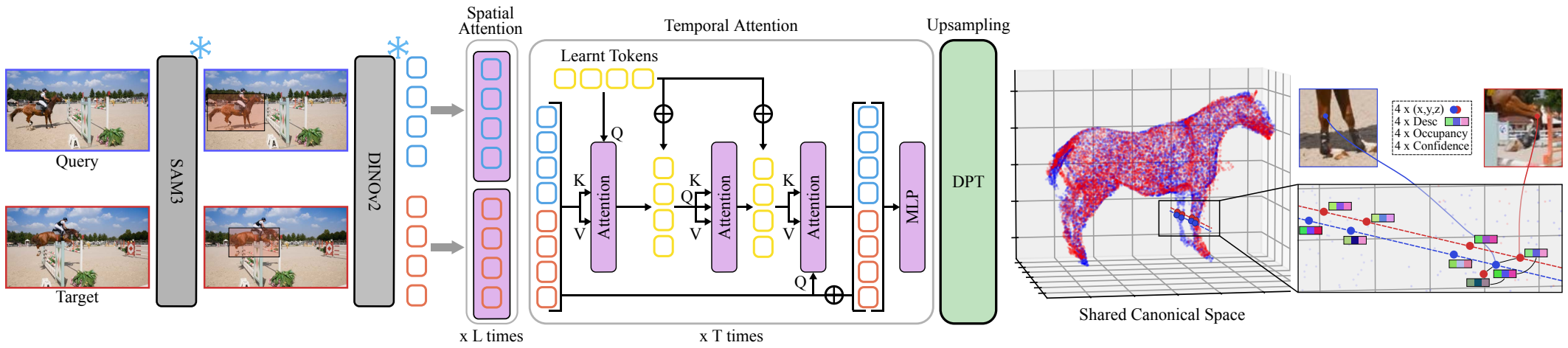}
    \vspace*{-8pt} \caption{\textbf{CEFFYL architecture overview.} DINOv2 features are extracted from SAM3 generated masks. Per-frame spatial attention is calculated before these features read-write information between learned temporal aggregation tokens. Lastly, DPT heads upsample features back to original image resolution and extract shared canonical pointmaps, occupancy volumes and descriptors.}
   \label{fig:architecture}
\end{figure}

\subsection{Architecture}
\label{sec:architecture}
The architecture of CEFFYL can be seen in Figure~\ref{fig:architecture}. Our model takes as input a query image and a target image, $I^{Q}, I^{T} \in \mathbb{R}^{H \times W \times 3}$. Firstly, masks $m^{Q}, m^{T} \in [0,1]^{H \times W}$ are predicted using SAM3~\citep{carion2025sam} to localise the object in each image. In the query image, we use point queries as prompts for SAM3 and propagate the mask.
We use a DINOv2 \citep{oquab2024dinov2} image backbone to extract features within the object bounding box: $P^{Q}, P^{T} \in \mathbb{R}^{N \times E}$, where $N$ is the number of patches and $E$ is the feature dimension.

\noindent \textbf{Spatial Attention.}
Our spatial attention blocks process each frame independently, with $L$ self-attention transformer blocks. We use RoPE~\citep{su2024roformer} position embeddings.

\noindent \textbf{Temporal Attention.}
After $L$ layers of spatial attention, we share information across the query/target pair, processing each layer's token set independently. Unlike previous works that use global attention for cross-frame context, we learn a set of aggregation tokens, which cross-attend to the patch tokens, self-attend, and then broadcast updates to the patch tokens. Specifically, we begin by adding learnt query/target indicator embeddings $e_{Q},e_{T} \in \mathbb{R}^{E}$ to each frame's tokens:
\begin{equation}
Z = \begin{bmatrix} P^{Q} + e_{q} \\ P^{T} + e_{t} \end{bmatrix} \in \mathbb{R}^{(2N) \times E}
\end{equation}
Learnt aggregation tokens  $M \in \mathbb{R}^{N_{m} \times E}$ then collect information from $Z$ through cross-attention:
\begin{equation}
M \leftarrow M + Attn(M, Z, Z)
\end{equation}
where $Attn$ denotes the standard multi-headed attention operation (with inputs being queries, keys and values). The aggregation tokens then share information using self attention:
\begin{equation}
M \leftarrow M + Attn(M, M, M)
\end{equation}
The updated aggregated tokens then write information back through cross attention:
\begin{equation}
Z \leftarrow Z + Attn(Z, M, M)
\end{equation}
followed by an MLP. The output is reshaped to $P^{Q}, P^{T} \in \mathbb{R}^{N \times E}$.

\noindent \textbf{DPT Upsampling.}
The initial patchification of the input images results in a feature resolution far below that of the original image $N << (H \times W)$. Point tracking requires fine-grained localisation, so we follow previous reconstruction works \citep{wang2024dust3r, mast3r_eccv24, wang2025vggt, Wang_2026_CVPR} and upsample using a Dense Prediction Transformer (DPT) head \citep{ranftl2021vision}. The output of each temporal attention layer is fed into the DPT head where it is fused and upsampled into one, dense output. The DPT head is also responsible for outputting the confidence of each amodal point $C \in \mathbb{R}^{H \times W \times A}$, and occupancy $O \in \mathbb{R}^{H \times W \times A}$.

\label{sec:desc}
\noindent \textbf{High-Dimensional Descriptors.}
We also propose a second DPT head which estimates amodal descriptor features for every pixel $D \in \mathbb{R}^{H \times W \times A \times F}$, where $F$ is the dimension size. This is used for local refinement, where target candidates in the canonical space are re-ranked according to their cosine similarity to the query's descriptor feature.

\noindent \textbf{Training Losses.}
Our method is trained with three losses. The first is a confidence-aware regression loss on the canonical pointmap outputs $X^{Q}, X^{T} \in \mathbb{R}^{H \times W \times A \times 3}$, supervised with the ground truth (for which details are provided in Section~\ref{sec:impl_details}). Specifically, we use a smooth L1 loss on each pointmap. Following prior works, we wrap this in a confidence-aware weighting:

\begin{equation}
\mathcal{L}_{conf} = \sum_{i \in \{Q,T\}} \sum_{j \in O} C^{i}_{j}  \overline{L1}(\hat{X^{i}_{j}} - X^{i}_{j}) - \alpha \log (C^{i}_{j})
\end{equation}

where $\overline{L1}$ is smooth L1, $i \in \{Q,T\}$ is the sample view of query or target, $j$ is any pixel in the object's occupancy mask $O \in \mathbb{R}^{H \times W \times A}$ and $C \in \mathbb{R}^{H \times W \times A}$ is the predicted confidence.

The second loss is a binary cross-entropy on the occupancy mask $O$, denoted $\mathcal{L}_{occup}$. We supervise with an equal number of positive (on-object) and negative (off-object) samples.

The final loss is an infoNCE loss \citep{Oord2018RepresentationLW} used to train the descriptor head. For each pair of training frames, we sample a random pixel coordinate from the object's mask in the query frame. The canonical vertex for this point is used to find the ``positive'' 2D pixel correspondence in the target frame. The pixels directly surrounding this are used as hard negatives. Our descriptor loss is therefore:
\begin{equation}
\mathcal{L}_{desc} = -\log \frac{\exp(d_{q}^{T}d_{t} / \tau)}{\exp(d_{q}^{T}d_{t} / \tau) + \sum_{k=1}^{K} \exp(d_{q}^{T}d_{n_{k}} / \tau)}
\end{equation}
where $d_q, d_t$ denote the descriptors for the query and target correspondence and $d_{n_{k}}$ denote the descriptors for the negative  pixels.

Although all components of the model can be learnt together, we find that it is better to first train a model without a descriptor head using $\mathcal{L}_{stage1} = \mathcal{L}_{conf} + \mathcal{L}_{occup}$, and then freeze the network and only train the new DPT descriptor head using $\mathcal{L}_{stage2} = \mathcal{L}_{desc}$.

\section{Experiments}
\label{sec:experiments}

\begin{figure}[t]
    \centering
    \includegraphics[width=\linewidth]{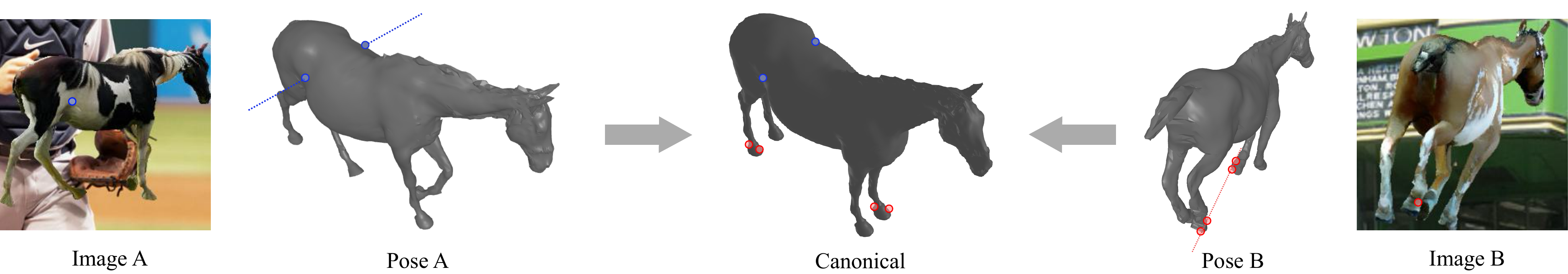}
    \caption{\textbf{Training data generation pipeline.} A ray is shot through each pixel into the posed mesh, the intersections are transformed back to the rest pose and then stored in the amodal representation. } %
    \vspace*{-12pt}
    \label{fig:train_data_gen}
\end{figure}

\subsection{Training Data and Implementation Details}
\label{sec:impl_details}

We train CEFFYL using the VarenPoser dataset \citep{Lyu_2026_CVPR}, which contains 1171 object-centred clips of synthetic posed horses on random backgrounds, complete with shape, camera, and pose annotations. 
To generate ground-truth amodal pointmaps, we raycast from camera pixels to the mesh (see Figure~\ref{fig:train_data_gen}). Each intersection is transformed into the canonical rest pose using the inverse pose parameters. For every populated pixel coordinate $(x_i, y_i)$ at amodal layer $a$, we set the ground-truth occupancy $O[y_i, x_i, a] = 1$. 
Additionally, we record the exact vertex ID for each intersection to establish cross-frame pixel correspondences for training the descriptor head. To optimise data generation while maintaining sufficient supervision, we only raycast a random $10\%$ of pixels every $5^{\text{th}}$ frame, yielding a final training set of 1160 sequences of 120 frames each.

The input images are cropped around the SAM3 predicted masks with a buffer of 10 pixels and resized to $518 \times 518$ resolution. For DINOv2, we utilise the pre-trained ViT-L. We use $L=4$ frame spatial attention blocks as in \cite{wang2025vggt, Wang_2026_CVPR}. We use $T=4$ temporal blocks, each with 3 multi-headed attention layers, 64 learnt tokens of dimension 1024, a two-layer MLP with a hidden dimension of 4096, GELU activation, and a linear projection back to the original dimension of 1024. All attention blocks use 8 attention heads. We use a batch size of 12, learning rate of $5e^{-5}$ over $100k$ training pairs for $50k$ steps, with a warmup of $500$ steps and cosine annealing to $5e^{-6}$. For stage 2, we train for $2000$ steps with a learning rate of $1e^{-4}$. Training takes 12 hours on one H100 GPU.

\subsection{``Showground'' and other Evaluation Datasets}
\label{sec:eval_datasets}
We introduce a new benchmark for long-term tracking with pose variations. We select 10 publicly available videos from Wikimedia Commons, with creative commons licenses, of horses competing in indoor and outdoor show grounds. These videos range from 701 to 1961 frames per clip (compared to $\le$ 300 frames in Horse10 dataset~\citep{mathis2021pretraining} and $\le$ 104 in TAP-Vid-DAVIS~\citep{doersch2022tap}) and often depict horses galloping, turning quickly and jumping over barriers (see sample frames in Figure~\ref{fig:main}). We hire two annotators (an initial labeller and a second reviewer) to annotate every 5th frame for a pre-defined set of points. There is an average of 6.8 points per clip, annotated around common body parts such as nose, ears, knee joints and tail, and these are hand annotated by a single annotator for consistency. We refer to this benchmark as ``Showground". Further detail and statistics can be found in Section~\ref{sec:supp_showground_annots}.

Additionally, we evaluate on two established benchmarks: Horse10 \citep{mathis2021pretraining}, which includes 30 videos of horses being led by a human, and has been used to evaluate point trackers (e.g., ~\cite{sun2024refining,harley2025alltracker}). 
The second benchmark is the PFERD \citep{li2024poses} dataset, with videos of horses fitted with roughly 130 motion capture markers, providing us with both pose parameters and 2D point tracks, but unfortunately no visibility annotations. We estimate visibility by calculating self-occlusion from the depth of the predicted pose mesh and occlusion by the person leading the horse. In total, we pick 10 240-frame clips from across 3 PFERD horses.

As is consistent with point tracking works~\citep{doersch2022tap, harley2025alltracker}, we primarily evaluate models with the $d_{avg}$ metric. This measures the average percentage of points which fall within pixel thresholds of $[1,2,4,8,16]$ after normalising resolution to $256 \times 256$.

\subsection{Point Tracking Results}
\label{sec:main_results}

\begin{table}[t]
\caption{Comparative results for $d_{avg}$ on three benchmarks - Horse10, PFRED and our newly introduced long-term Showground Horse benchmark.}
\vspace*{-12pt}
\label{tab:main_results}
\begin{center}
\resizebox{0.80\linewidth}{!}{
\begin{tabular}{ll|ccc}
\hline
Models &  & Horse10 & PFERD & Showground \\
\hline
CoTracker3~\citep{Karaev_2025_ICCV} &  & 46.7 & 50.6 & 23.1 \\
AllTracker~\citep{harley2025alltracker} & & 49.0 & 55.3 & 38.6 \\
PointSt3R~\citep{guerrier2026pointst3r} &  & 47.6 & 51.5 & 41.2 \\
DINOv2 NN~\citep{oquab2024dinov2} &  & 40.3 & 50.5 & 47.6 \\
DINO-Tracker~\citep{tumanyan2024dino} &  & 42.5 & 51.6 & -- \\
GeoAware-SC~\citep{zhang2024telling} &  & 45.6 & 48.3 & 48.2 \\
MARCO~\citep{cuttano2026marco} &  & 49.3 & 54.2 & 50.0 \\
DensePose-CSE~\citep{neverova2020continuous} & & 37.3 & 56.0 & 34.1 \\
OmniX~\citep{jiang2026omnix} &  & 19.7 & 35.8 & 1.4 \\
St4RTrack~\citep{st4rtrack2025} &  & 12.2 & 40.7 & 7.7 \\
\hline
CoTracker3~\citep{Karaev_2025_ICCV} & +SAM3 & 48.9 & 67.7 & 36.1 \\
AllTracker~\citep{harley2025alltracker} & +SAM3 & 54.3 & 65.5 & 47.1 \\
PointSt3R~\citep{guerrier2026pointst3r} & +SAM3 & 51.7 & 63.5 & 42.4 \\
DINOv2 NN~\citep{oquab2024dinov2} & +SAM3 & 45.6 & 69.7 & 58.5 \\
DINO-Tracker~\citep{tumanyan2024dino} & +SAM3 & 46.0 & 63.4 & -- \\
GeoAware-SC~\citep{zhang2024telling} & +SAM3 & 48.0 & 64.1 & 52.9 \\
MARCO~\citep{cuttano2026marco} & +SAM3 & \underline{54.8} & 73.3 & \underline{59.0} \\
DensePose-CSE~\citep{neverova2020continuous} & +SAM3 & 38.8 & 57.6 & 42.2 \\
OmniX~\citep{jiang2026omnix} & +SAM3 & 5.9 & 25.4 & 1.4 \\
St4RTrack~\citep{st4rtrack2025} & +SAM3 & 21.9 & 38.0 & 24.6 \\
\hline
DualPM~\citep{Kaye_2025_CVPR} &  & 53.5 & \underline{74.9} & 54.2 \\
CEFFYL &  & \textbf{63.4} & \textbf{83.9} & \textbf{62.3} \\
\hline
\end{tabular}}
\vspace*{-12pt}
\end{center}
\end{table}

\begin{figure}[t]
    \centering
    \includegraphics[width=\linewidth]{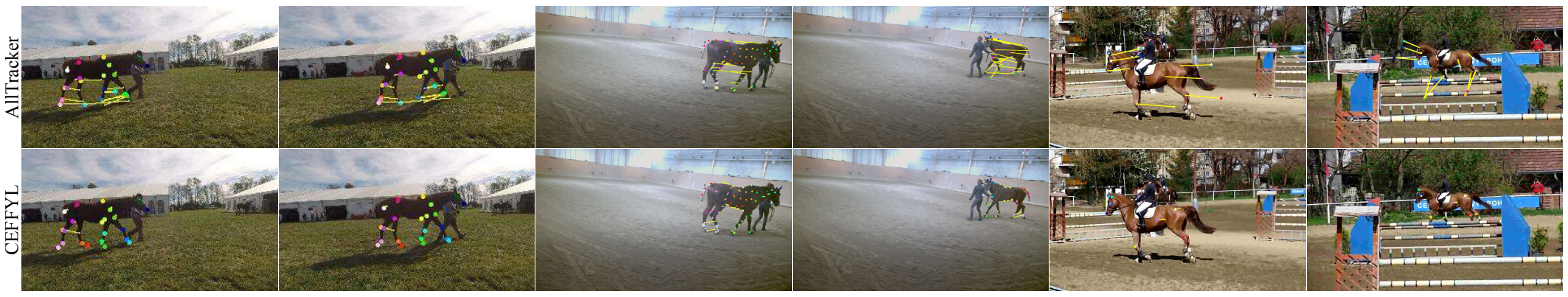}
    \caption{Qualitative examples of point tracks on Horse10 (left), PFERD (middle) and Showground (right). Coloured points are predictions. Yellow lines show distances to ground truth. The top row shows AllTracker using the SAM3 detector; the bottom row shows CEFFYL.}
    \vspace*{-12pt}
    \label{fig:main_qual_example}
\end{figure}

In Table~\ref{tab:main_results}, we compare CEFFYL to state-of-the-art baselines across three paradigms: point tracking \citep{harley2025alltracker, Karaev_2025_ICCV}, correspondence \citep{tumanyan2024dino, oquab2024dinov2, zhang2024telling, cuttano2026marco}, and dynamic reconstruction \citep{guerrier2026pointst3r, jiang2026omnix, st4rtrack2025}, as well as precursors to our work, DensePose-CSE~\citep{neverova2020continuous} and DualPM \citep{Kaye_2025_CVPR}.

As CEFFYL and DualPM rely on object masks, we evaluate all baselines using both full images and objects localised via SAM3. Constraining the search space predictably improves traditional methods: AllTracker, CoTracker3, and PointSt3R gain up to $+5.3$, $+2.2$, and $+4.1$ points on Horse10, and $+8.5$, $+13.0$, and $+1.2$ on Showground. However, CEFFYL still outperforms the strongest tracker variant (AllTracker+SAM3) by $+9.1$, $+18.4$, and $+15.2$ points on Horse10, PFERD, and Showground, respectively. PFERD proves especially difficult for traditional trackers, as markers on the object boundary frequently slip onto the background.
Against 2D correspondence models, CEFFYL outperforms the strongest baseline, MARCO \citep{cuttano2026marco}, by $+8.6$, $+10.6$, and $+5.7$ points on Horse10, PFERD, and Showground. Since these baselines also rely on DINOv2 features, this margin isolates the impact of CEFFYL's design, demonstrating that our performance gains stem from explicit 3D shape modelling rather than feature representations alone.

\begin{wrapfigure}{r}{0.34\linewidth}
    \vspace{-\intextsep}
    \centering
    \includegraphics[width=\linewidth]{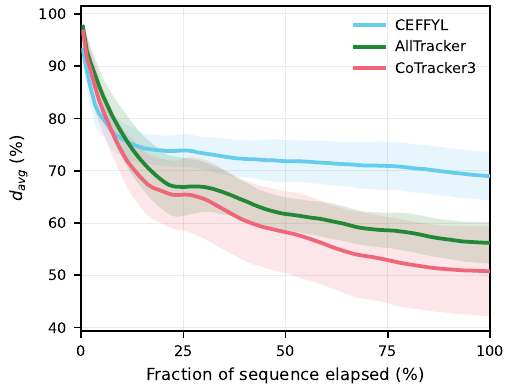}
    \caption{Tracking accuracy $d_{avg}$ vs. fraction of sequence elapsed.}
    \vspace*{-12pt}
\label{fig:acc_v_frames}
    \vspace{-\intextsep}
\end{wrapfigure}
Dynamic 4D reconstruction methods underperform point trackers and correspondence models on these benchmarks. Interestingly, their accuracy drops when combined with SAM3, likely because they rely on full-frame context.

Compared to DualPM \citep{Kaye_2025_CVPR}, which uses single frames, CEFFYL achieves consistent improvements of $+9.9$, $+9.0$, and $+8.1$ points across the three datasets. This confirms the advantage of our architecture, particularly the temporal layers. We further confirm this by re-training DualPM on the same data as CEFFYL in Section~\ref{sec:ablations}.

To analyse long-term robustness, Figure~\ref{fig:acc_v_frames} plots tracking performance ($d_{avg}$) over time for the five longest Horse10 sequences. CEFFYL maintains performance for significantly longer, finishing $13$ and $18$ points higher than AllTracker and CoTracker3.

\begin{table}[t]
\centering
\caption{Occlusion accuracy (OA) and Average Jaccard (AJ) for our three benchmarks.}
\vspace*{-6pt}
\label{tab:vis_results}
\resizebox{0.55\linewidth}{!}{
\begin{tabular}{l|ll|ll|ll}
\hline
                  & \multicolumn{2}{c|}{Horse10} & \multicolumn{2}{c|}{PFERD} & \multicolumn{2}{c}{Showground} \\
\hline
Model             & OA               & AJ               & OA               & AJ               & OA               & AJ            \\
\hline
AllTracker        & \underline{77.7} & 36.2             & 61.3             & \underline{28.9} & \underline{70.5}             & \underline{22.8}          \\
AllTracker + SAM3 & 72.6             & \underline{38.1} & \underline{63.6} & 28.6             & 66.2    & 14.3 \\
CEFFYL            & \textbf{87.9}    & \textbf{49.6}    & \textbf{75.4}    & \textbf{47.7}    & \textbf{79.3} &  \textbf{36.7} \\
\hline
\end{tabular}}
\vspace*{-6pt}
\end{table}

Table~\ref{tab:vis_results} reports occlusion accuracy (OA) and average Jaccard (AJ). CEFFYL outperforms AllTracker by $+10.2$ and $+11.8$ points in OA on Horse10 and PFERD, proving the efficacy of our amodal predictions at understanding occlusions. On Showground, where SAM3 actually harms AllTracker's visibility metrics, CEFFYL outperforms the baseline by $+8.8$ in OA and $+13.9$ in AJ.

\begin{figure}[t]
    \centering
    \includegraphics[width=\linewidth]{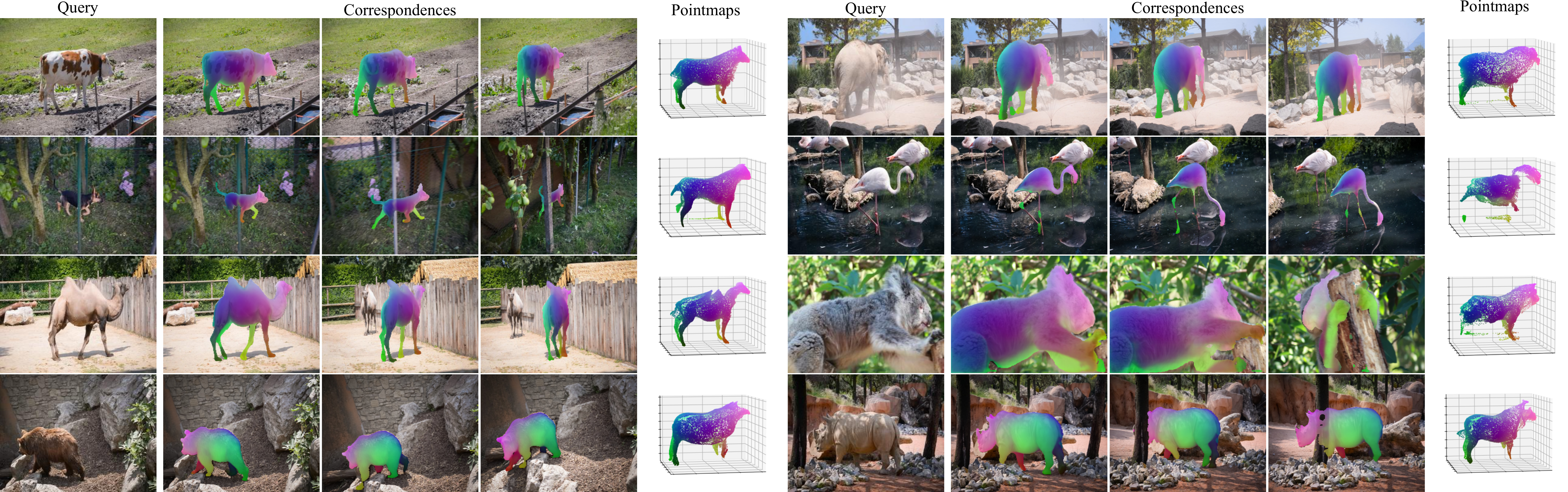}
    \vspace*{-15pt}
    \caption{Zero-shot generalisation of CEFFYL (trained only on horses) to other animals.}
    \label{fig:other_animals}
\end{figure}

\subsection{Other Categories and Generalisation}
\label{sec:other_animal_eval}
In order to better understand the generalisability of our method, we investigate both zero-shot generalisation to unseen animal categories as well as training and evaluation on two further categories (dogs and cats) with synthetic training data and new benchmark annotations.

\noindent \textbf{Zero-Shot Category Generalisation.}
CEFFYL is trained specifically on horses. However, we show strong generalisation for dense correspondence on a number of other animals in Figure~\ref{fig:other_animals}. The points are simply coloured by their position in the canonical space. The pointmap reconstructions also highlight how the model warps the shape to fit new instances (e.g. notice the humps on the camel, the protruding of the tail of the dog, and the flattening of the face for the koala). We also draw attention to failure cases: the elephant shows good correspondence but the trunk fails to materialise in the pointmap, and although for the flamingo the model warps the point map to the body and head with surprising success, it struggles to track the thin legs.

\begin{table}[t]
\caption{Tracking performance $d_{avg}$ for CEFFYL trained on different animals as well as a jointly trained model. We report accuracy for Horse10 and the three Showground benchmarks (Horse, Dog, Cat), as well a total. AllTracker performance is also reported for comparison.}
\label{tab:other_animal_quant}
\begin{center}
\begin{tabular}{l|l|lll|l}
\hline
Model             & Horse10 & SG Horse & SG Dog & SG Cat & SG All \\
\hline
AllTracker        & 49.0 & 38.6 & 42.4 & 36.0 & 39.0 \\
AllTracker + SAM3 & 54.3 & 47.1 & 51.2 & 36.1 & 44.8 \\
\hline
CEFFYL (default: Horse)          & \underline{63.4} & \underline{62.3} & 55.3 & 36.5 & 51.4 \\
CEFFYL-Dog        & 52.5 & 55.8 & \underline{64.6} & 50.3 & \underline{56.9} \\
CEFFYL-Cat        & 48.3 & 54.2 & 60.9 & \underline{51.7} & 55.6 \\
\hline
CEFFYL-Joint      & \textbf{65.0} & \textbf{62.5} & \textbf{65.5} & \textbf{55.6} & \textbf{61.2} \\
\hline
\end{tabular}
\end{center}
\end{table}

\noindent \textbf{Extending Showground to Other Animals.} We extend Showground by manually annotating 10 challenging videos of dogs and 10 of cats, following the protocol from our Horse benchmark. This allows us to quantitative evaluate CEFFYL's generalisation. Details in Section~\ref{sec:supp_showground_annots}.

\noindent \textbf{Generalisation to Other Categories and Joint Training.} We train two models, one on synthetic sequences of dogs and another on cats. We use publicly available meshes and pose them according to reference photos for each breed using pre-trained key point detectors. Sequences are then created by interpolating between two poses, adding random camera motion and following Section~\ref{sec:impl_details}. We also train a joint model on all sequences of horses, dogs and cats (CEFFYL-Joint). %
The results can be found in Table~\ref{tab:other_animal_quant}. 
Our method consistently outperforms AllTracker~\citep{harley2025alltracker} (with and without SAM3) on Showground.
As expected category-specific benchmarks perform the best in-domain. Interestingly, the model trained on all three categories performs the best across the benchmarks. This further supports the generalisation of our method. Further implementation details can be found in Section~\ref{sec:supp_synth_animal_data}.

\subsection{Ablations}
\label{sec:ablations}
We perform our ablations using Horse10 and Showground Horse for comparisons across both short and long sequences.

\noindent \textbf{Training on VarenPoser Data.} To understand the effect of our training data, we use the same VarenPoser \cite{Lyu_2026_CVPR} data to train both AllTracker~\citep{harley2025alltracker} (our best point tracking competitor) and DualPM~\citep{Kaye_2025_CVPR}. See details of this training in the supplementary Section~\ref{sec:supp_vp_training_details}.
Table~\ref{tab:ft_results} shows that fine-tuning AllTracker increases performance on Horse10 but still underperforms CEFFYL by $5.0$ points, while it harms performance on Showground by $6.7$ points. This confirms that object-specific training data is not the reason for our boost in performance. When re-training DualPM with VarenPoser, performance drops.

\begin{table}[t]
\centering
\caption{Ablation results for (a) the effect of VarenPoser training data,
(b) the contribution of individual model components on
$d_{avg}$, (c) descriptor training and (d) employing global
attention in the temporal layers or different numbers of learnt aggregation
tokens.  SG denotes the Showground.}
\label{tab:ft_module_results}
\footnotesize
\setlength{\tabcolsep}{5pt}
\vspace{-8pt}
\begin{subtable}[t]{0.4\linewidth}\centering
\caption{Effect of VarenPoser data}\label{tab:ft_results}
\begin{tabular}{l|l|c|c}
\hline
Model & Train Data & Horse10 & SG \\ \hline
AllTracker & Kubric+mix & 54.3 & 47.1 \\
AllTracker & VarenPoser F.T. & \underline{58.4} & 40.4 \\ \hline
DualPM & Animodel & 53.5 & \underline{54.2} \\
DualPM & VarenPoser & 49.6 & 47.6 \\ \hline
CEFFYL & VarenPoser & \textbf{63.4} & \textbf{62.3} \\ \hline
\end{tabular}
\end{subtable}\hfill
\begin{subtable}[t]{0.52\linewidth}\centering
\caption{Component ablation}\label{tab:module_results}
\begin{tabular}{ccc|c|c}
\hline
Spat. A. & Temp. A. & Desc. Head & Horse10 & SG \\ \hline
\checkmark & & & 55.5 & 56.7 \\
\checkmark & \checkmark & & 62.2 & \underline{61.8} \\
\rowcolor{lightgray}
\checkmark & \checkmark & \checkmark & \textbf{63.4} & \textbf{62.3} \\ \hline
\end{tabular}
\end{subtable}
\begin{subtable}[t]{0.45\linewidth}\centering
\caption{Descriptor training}\label{tab:desc_training}
\begin{tabular}{l|l|c|c}
\hline
Training & Inference & Horse10 & SG \\ \hline
Joint & NN & 60.6 & 61.1 \\
Joint & NN + Desc. & \underline{62.2} & 61.6 \\ \hline
Two-Stages & NN & \underline{62.2} & \underline{61.8} \\
\rowcolor{lightgray}
Two-Stages & NN + Desc. & \textbf{63.4} & \textbf{62.3} \\ \hline
\end{tabular}
\end{subtable}\hfill
\begin{subtable}[t]{0.55\linewidth}\centering
\vspace{-9pt}\caption{Global attention vs. learnt tokens}\label{tab:temporal_ablation}
\begin{tabular}{lc|c|c}
\hline
Model & No. Tokens & Horse10 & SG \\ \hline
Global Attn & 0 & 59.8 & 61.0 \\
Learnt Agg. Tokens & 16 & 62.0 & 61.4 \\
Learnt Agg. Tokens & 32 & \underline{62.1} & \underline{61.5} \\
\rowcolor{lightgray}
Learnt Agg. Tokens & 64 & \textbf{62.2} & \textbf{61.8} \\
Learnt Agg. Tokens & 128 & 60.8 & \textbf{61.8} \\ \hline
\end{tabular}
\end{subtable}
\end{table}

\noindent \textbf{Component Contributions.} We determine the contribution of each of our major architecture choices in Table~\ref{tab:module_results}. Adding temporal attention, we see consistent performance increases of $+6.7$ points for Horse10 and $+5.1$ points for Showground benchmarks. Adding the descriptor head, we see a boost of $+1.1$ points on Horse10 and $+0.5$ point increase on Showground, likely due to the subjects filling a smaller portion of the screen which means the top-$k$ can include more distractors.

\noindent \textbf{Descriptor Training Strategies.} We ablate our two-stage training in Table~\ref{tab:desc_training}. For joint training, we add the infoNCE loss $\mathcal{L}_{desc}$ to the main loss $\mathcal{L}_{stage1}$. The descriptor head consistently adds performance over the models without it. Best performance is achieved with our two-stage training.

\noindent \textbf{Learnt Aggregation vs. Global Attention.} We ablate the contribution of our temporal attention module over global attention. Our global attention model is similar to VGGT \citep{wang2025vggt}: global attention layers are interleaved between frame attention layers, and the outputs are concatenated before entering the DPT head. From Table~\ref{tab:temporal_ablation}, our temporal aggregation attention outperforms global attention layers by $+2.4$ points. We also ablate the number of learned tokens: 64 learned tokens marginally outperforms 16 and 32, and 128 is worse.

Additional ablations on model capacity, descriptor top-\textit{k}, descriptor dimension, DINOv2 backbone size, training-pair strides, DINOv2 fine-tuning, contribution of 3D modelling and detection jitter are in the supplementary Section~\ref{sec:supp_ablations}.

\noindent \textbf{Limitations.}
Although CEFFYL shows impressive zero-shot dense correspondence for even for unseen animals, it requires separate models or a more diverse training dataset to extend to other categories. This dense matching is also more expensive and time-consuming to compute when compared to smaller, generalisable point trackers (see supplementary Section~\ref{sec:supp_speed_size}). Lastly, although visibility can be predicted with amodal layer predictions, this can falter when the object is heavily occluded, and it cannot reliably handle occlusions by other objects.

\section{Conclusion}
CEFFYL maps pairs of images to amodal pointmap representations in a shared canonical space. This allows the model to understand the shape and pose of the object as well as how the views relate to one another. Our work is able to achieve state-of-the-art performance on three category-specific benchmarks, outperforming generalisable point trackers, correspondence models, 4D reconstruction methods, and also prior work which attempted canonical mapping using a single frame. Our work also introduces a new challenging benchmark called Showground, which evaluates long-term point tracking on keypoints of running and jumping horses. We show robust zero-shot dense correspondence generalisation to other quadruped and biped animals, train models for two additional categories (dogs and cats) and present extensive ablations to support the efficacy of our architecture.

\paragraph{Acknowledgments}
This work was supported by EPSRC Program Grant Visual AI~(EP/T028572/1). R.~Guerrier is supported by EPSRC Doctoral Training Program (DTP). A.~W.~Harley participated in an advisory capacity; no models or data were accessed by Meta. 
The authors acknowledge the use of resources provided by the Isambard-AI National AI Research Resource (AIRR). Isambard-AI is operated by the University of Bristol and is funded by the UK Government’s Department for Business, Innovation, Science and Trade (DBIST) via UK Research and Innovation; and the Science and Technology Facilities Council [ST/AIRR/I-A-I/1023]. 
We acknowledge the usage of GPU Node
hours granted as part of UoB Allocation (0251-3046-2695-1) ``Hand Object Interaction Reconstruction'' (Sep 2026 - Dec 2026), AIRR Innovator project ``5D Hand-Object Interaction Modelling from In-the-wild Videos'' (Mar 2026 - Sep 2026) and AIRR Gateway project ``HOI Foundational Model from Egocentric Data'' (Dec 2025 - Mar 2026). 

\noindent \textbf{AI Use Statement.}
We used generative AI tools to refine equations annotations, provide additional relevant prior works, assist in coding and to help generate, clean and format our synthetic dog and cat training datasets. We have reviewed all of the AI assisted work. We \underline{do not} use these tools to develop theoretical models or conceptual frameworks, formulate mathematical claims, provide critical ingredients for proving mathematical claims, assist in the writing of proofs, propose or refine hypothesis, design or provide feedback on research methodology or experiments, implement methods, assist with translation, support qualitative and thematic data analysis or interpret results. We take responsibility for the final content of this work, including text, claims or artifacts produced with the aid of generative AI.

\bibliography{references}
\bibliographystyle{preprint}

\newpage

\appendix
\section{Appendix}

\subsection{Project Webpage}
\label{sec:supp_video_desc}
On the project's webpage (\url{https://rhodriguerrier.github.io/CEFFYL}), we provide videos showcasing qualitative examples of our model, CEFFYL. The first video begins with examples of dense correspondence for sequences from the Showground benchmark, where each pixel is coloured by its position in the canonical space. We then show a visualisation of the query and target frames alongside their reconstructions (with amodal layers clearly labelled) and point tracking estimates for a sample video. Finally, we show both dense correspondence and point tracking estimates of our joint model on a number of unseen animals, taken from the DAVIS segmentation benchmark~\citep{pont20172017}. A further video can be found below showing comparisons of AllTracker~\citep{harley2025alltracker} (with SAM3 input) and CEFFYL (category-specific and joint) on two examples from Horse10~\citep{mathis2021pretraining} and each of the Showground subsets.

\subsection{Model Speed \& Size}
\label{sec:supp_speed_size}
\begin{figure}[t]
    \centering
    \includegraphics[width=\linewidth]{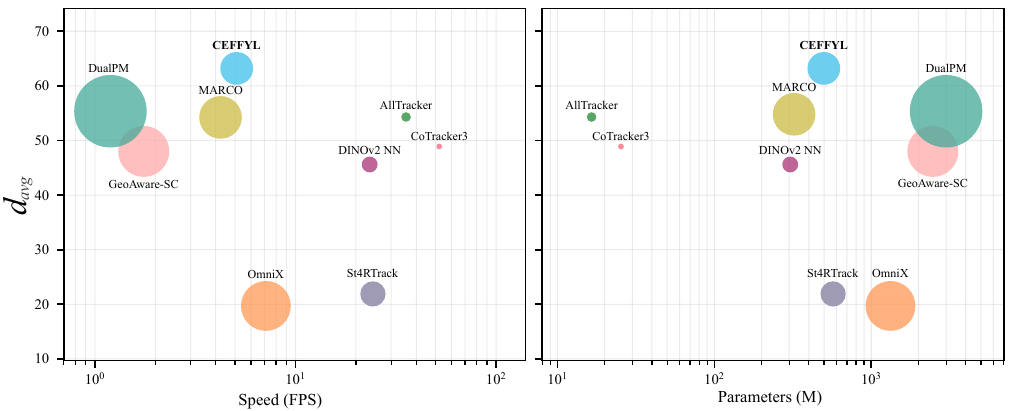}
    \caption{Tracking accuracy $d_{avg}$ on Horse10 against inference speed (left) and the model parameters (right). Bubble area is proportional to GFLOPs per frame.}
    \label{fig:cost}
\end{figure}

Figure~\ref{fig:cost} reports comparisons on speed and number of parameters for CEFFYL and a number of correspondence, 4D reconstruction and point tracking models. Correspondence models MARCO~\citep{cuttano2026marco} and GeoAware-SC~\citep{zhang2024telling} both underperform our work, CEFFYL, on tracking accuracy whilst also being slower during inference. MARCO is only slightly smaller on parameters, whilst GeoAware-SC is a much larger model. Although 4D reconstruction models OmniX~\citep{jiang2026omnix} and St4RTrack~\citep{st4rtrack2025} are slightly faster during inference and roughly comparable on parameter size, they come no where near the tracking accuracy achieved by CEFFYL. Point trackers, such as AllTracker~\citep{harley2025alltracker} and CoTracker3~\citep{Karaev_2025_ICCV}, do not perform 3D object modelling, so they are therefore more lightweight and faster than our work. However, they trade tracking accuracy for this advantage. The work of DualPM~\citep{Kaye_2025_CVPR}, which is the closest work to ours, is slower, larger and less accurate at tracking than CEFFYL.

\subsection{Addressing PFERD-VarenPoser Motion Overlap}
\label{sec:supp_pferd_overlap}
\begin{table}[!htbp]
\caption{Tracking accuracy $d_{avg}$ on 10 240-frame sequences from ID=3 sequences in the PFERD dataset. This subject has specifically never been seen by the VarenPoser dataset, used in our training.}
\label{tab:pferd_id_3}
\begin{center}
\begin{tabular}{l|l}
\hline
Model & $d_{avg}$ \\
\hline
AllTracker~\citep{harley2025alltracker} & 55.5 \\
\hline
AllTracker + SAM3 & 67.3 \\
DualPM~\citep{Kaye_2025_CVPR} & \underline{81.1} \\
CEFFYL & \textbf{88.6} \\
\hline
\end{tabular}
\end{center}
\end{table}

We use the VarenPoser dataset \citep{Lyu_2026_CVPR} to generate our amodal pointmaps and to train CEFFYL. However, the motion of the synthetic subjects in the VarenPoser dataset is based on the dynamics of the PFERD \citep{li2024poses} motion capture markers. As we use sequences of PFERD in our main evaluation, it is important to disentangle the effect of this training similarity on the evaluation. Specifically, we construct a second PFERD evaluation with 10 240-frame sequences taken from the ID=3 miniature horse, as this is the only unseeen subject by the VarenPoser dataset. The results of this additional evaluation can be seen in Table~\ref{tab:pferd_id_3}. As expected, AllTracker \citep{harley2025alltracker} performs roughly similar as on the original PFERD evaluation (which uses three horse subjects, two of which seen by VarenPoser), and a similar message persists for the efficacy of using SAM3 for increasing tracking performance. DualPM \citep{Kaye_2025_CVPR} outperforms AllTracker by a large margin of $13.8$ percentage points, as expected and consistent with the $11.3$ point increase we see in the main evaluation. Our model, CEFFYL, increases this gain further with increases of $7.5$ and $21.3$ percentage points over DualPM and AllTracker, respectively.

\subsection{VarenPoser Ablation Training Details}
\label{sec:supp_vp_training_details}
In the ablations Section~\ref{sec:ablations}, we discuss the effect that VarenPoser training data has on AllTracker~\citep{harley2025alltracker} and DualPM~\cite{Kaye_2025_CVPR}. Specifically, we fine-tune AllTracker for 5k steps (performance does not improve with longer training) using 5k 24-frame VarenPoser clips (where the posed mesh is used to extract point tracks as in \cite{zheng2023pointodyssey}) mixed with 5k samples from Kubric~\citep{greff2022kubric}. For DualPM, we follow the original implementation details and train end-to-end with 30k samples for 100k training steps. We train DualPM from scratch as the canonical shapes of the Animodel \citep{jakab2024farm3d} and VarenPoser datasets do not match.

\subsection{Additional Ablations}
\label{sec:supp_ablations}

\begin{table}[!htbp]
\centering
\caption{Ablation results for model capacity, top-$k$ re-ranking, and descriptor
dimension. SG denotes the Showground dataset.}
\label{tab:descriptor_ablation}
\footnotesize
\setlength{\tabcolsep}{5pt}
\vspace*{-8pt}
\begin{subtable}[t]{0.43\linewidth}\centering
\caption{Model capacity}\label{tab:module_cap_results}
\begin{tabular}{cc|c|c}
\hline
Spat. Layers & Temp. Layers & Horse10 & SG \\ \hline
1  & 1 & 60.4 & 61.0 \\
2  & 2 & 62.1 & 61.3 \\
\rowcolor{lightgray}
4  & 4 & \underline{62.2} & \textbf{61.8} \\
8  & 4 & \textbf{62.6} & \underline{61.6} \\
16 & 4 & 61.4 & 61.4 \\ \hline
\end{tabular}
\end{subtable}\hfill
\begin{subtable}[t]{0.22\linewidth}\centering
\caption{Top-$k$ re-ranking}\label{tab:desc_rerank}
\begin{tabular}{c|c|c}
\hline
Top-$k$ & Horse10 & SG \\ \hline
1 & 62.2 & 61.8 \\
5 & 63.0 & 62.1 \\
10 & \underline{63.3} & \underline{62.2} \\
\rowcolor{lightgray}
25 & \textbf{63.4} & \textbf{62.3} \\ \hline
\end{tabular}
\end{subtable}\hfill
\begin{subtable}[t]{0.25\linewidth}\centering
\caption{Descriptor dimension}\label{tab:desc_dim}
\begin{tabular}{c|c|c}
\hline
Dim. & Horse10 & SG \\ \hline
8 & 63.0 & 62.0 \\
16 & 63.2 & 62.0 \\
32 & \textbf{63.5} & 62.0 \\
\rowcolor{lightgray}
64 & \underline{63.4} & \textbf{62.3} \\
128 & \underline{63.4} & \underline{62.1} \\ \hline
\end{tabular}
\end{subtable}
\end{table}

\noindent \textbf{Model Capacity.} We also ablate the effect that the number of spatial and temporal attention layers has on the tracking performance. 
Best performance is achieved with 4 to 8 spatial attention layers and 4 temporal attention layers.

\noindent \textbf{Descriptor Top-$K$.} We ablate the effect of top-$k$ value in our descriptor re-ranking stage of inference in Table~\ref{tab:desc_rerank}. All values of $k > 1$ increase performance over simply considering the nearest neighbour from the canonical shape ($k=1$). Increasing $k>5$ pushes performance slightly. This is consistent across both datasets.

\noindent \textbf{Descriptor Dimension.} The effect of descriptor dimension length on tracking accuracy is reported in Table~\ref{tab:desc_dim}. Increasing the number of tokens does seem to have an effect on tracking performance. However, this clearly peaks around 64 and begins to fall off when moving up to 128. Descriptor dimension $F=64$ is the best option.

\begin{table}[!htbp]
\centering
\caption{Ablation of the impact of fine-tuning the DINOv2 backbone and contribution of the 3D canonical modelling.}
\label{tab:dino_ft_desc_only}
\footnotesize
\setlength{\tabcolsep}{5pt}
\vspace*{-8pt}
\begin{subtable}[t]{0.45\linewidth}
\centering
\caption{DINOv2 fine-tuning (FT)}
\label{tab:dino_ft_results}
\begin{tabular}{c|c|c}
\hline
Model & Horse10 & Showground \\
\hline
\rowcolor{lightgray}
CEFFYL & \textbf{63.4} & \textbf{62.3} \\
CEFFYL w. DINOv2 FT & 61.2 & 45.3 \\
CEFFYL w. LoRA FT & \underline{62.7} & \underline{58.7} \\
\hline
\end{tabular}
\end{subtable}
\hfill
\begin{subtable}[t]{0.45\linewidth}
\centering
\caption{Contribution of 3D modelling}
\label{tab:desc_only_results}
\begin{tabular}{c|c|c}
\hline
Model & Horse10 & Showground \\
\hline
\rowcolor{lightgray}
CEFFYL & \textbf{63.4} & \textbf{62.3} \\
CEFFYL w/o 3D & \underline{44.9} & \underline{50.1} \\
\hline
\end{tabular}
\end{subtable}
\end{table}

\begin{table}[!htbp]
\centering
\caption{Ablation results for the DINOv2 backbone size and training-pair stride length.}
\label{tab:dino_stride_results}
\footnotesize
\setlength{\tabcolsep}{5pt}
\begin{subtable}[t]{0.48\linewidth}
\centering
\caption{Training-pair stride length}
\label{tab:stride_results}
\begin{tabular}{l|c|c}
\hline
Strides & Horse10 & Showground \\
\hline
$[5]$ & 60.6 & 61.6 \\
$[5,10,15]$ & 61.9 & \textbf{61.8} \\
\rowcolor{lightgray}
$[5,10,...,20,25]$ & \underline{62.2} & \textbf{61.8} \\
$[5,10,...,30,35]$ & 61.8 & \textbf{61.8} \\
$[5,10,...,40,45]$ & \textbf{62.3} & \textbf{61.8} \\
\hline
\end{tabular}
\end{subtable}
\hfill
\begin{subtable}[t]{0.48\linewidth}
\centering
\caption{DINOv2 backbone size}
\label{tab:dino_results}
\begin{tabular}{c|c|c|c}
\hline
Backbone & Params. & Horse10 & Showground \\
\hline
ViT-B & 86M & 58.5 & 56.9 \\
\rowcolor{lightgray}
ViT-L & 304M & \textbf{62.2} & \underline{61.8} \\
ViT-G & 1.1B & \underline{61.4} & \textbf{63.2} \\
\end{tabular}
\end{subtable}
\end{table}

\noindent \textbf{Fine-Tuning DINOv2.} CEFFYL is trained with the DINOv2 backbone frozen. We ablate the effect that unfreezing this backbone during training. We fine-tune both the full set of weights and using LoRA~\citep{hu2022lora} for comparison. From Table~\ref{tab:dino_ft_results}, it is clear that both full fine-tuning and using LoRA during training drops performance, slightly on Horse10 and by quite a large margin on Showground.

\noindent \textbf{Effect of 3D Modelling.} To isolate the contribution of modelling the 3D canonical shape on overall performance, we train a model that only uses the descriptor features, without the canonical shape. This model only outputs descriptor features of 64 dimension, occupancy and confidence predictions from one DPT~\citep{ranftl2021vision} head. It is trained using the confidence-aware loss from the main paper, where the smooth L1 loss is replaced by the infoNCE~\citep{Oord2018RepresentationLW} used to train descriptors in stage 2. The results in Table~\ref{tab:desc_only_results} confirm that modelling the 3D canonical shape contributes significantly to the overall performance, as we see drops of 18.5 and 12.2 points on Horse10 and Showground, respectively.

\begin{wrapfigure}{r}{0.34\linewidth}
    \vspace{-\intextsep}
    \centering
    \includegraphics[width=\linewidth]{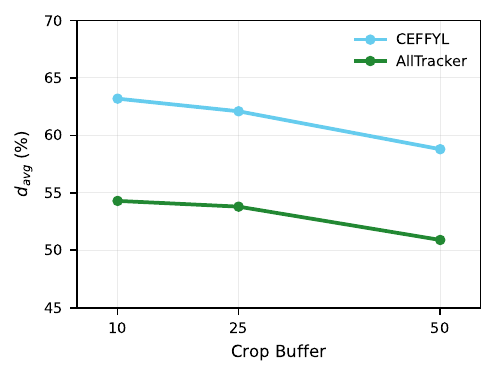}
    \caption{Tracking accuracy $d_{avg}$ on Horse10 when increasing the crop buffer.}
    \label{fig:jitter_gap}
    \vspace{-\intextsep}
\end{wrapfigure}

\noindent \textbf{Frame Strides.} During training, we present the model with two frames, a query and a target. As our frames are of a temporally consistent subject, we choose to ablate the effect that stride length has on tracking accuracy. We sample frame pairs from each stride value as in MASt3R \cite{mast3r_eccv24}, whereby the larger stride values are weighted higher for selection.
The results in Table~\ref{tab:stride_results} show that as stride length increases, so does performance. However, the gains seem to plateau after a maximum gap of 25 frames between the query and the target.

\noindent \textbf{DINOv2 Backbone.} We ablate the effect that the frozen DINOv2 feature extractor has on the tracking performance of our model. Specifically, we ablate over the base, large and giant variations of the DINOv2 model. From \ref{tab:dino_results}, both the large and giant variants offer a clear increase over the base model. ViT-L is chosen as although is performs worse on Showground, it performs better on Horse10 and reduces parameters considerably.

\begin{table}[!htbp]
\caption{Random detection jitter results for AllTracker and CEFFYL when using cropped image input.}
\label{tab:jitter_results}
\begin{center}
\begin{tabular}{l|lll}
\hline
Model    & (0,25) & (0.50) & (0,100) \\
\hline
AllTracker~\citep{harley2025alltracker} & 52.3 & 50.6 & 49.1 \\
CEFFYL & 60.3 & 58.7 & 55.9 \\
\hline
\end{tabular}
\end{center}
\end{table}

\noindent \textbf{Detection Jitter.} Our model uses mask detections for cropping around the object. We ablate the effect that the detection stability has on downstream tracking performance. We conduct this ablation in two ways. Firstly, we record the tracking accuracy of both AllTracker \citep{harley2025alltracker} (with the SAM3 detector) and our work for Horse10 when changing the number of pixels between the object and the edge of the crop. It is clear from Figure~\ref{fig:jitter_gap} that performance drops as the buffer increases and the crop is wider around the object. However, we see that this effect also occurs for AllTracker. In fact, the gap between our model and AllTracker stays relatively stable (e.g. $+8.9$ for a buffer of 10 pixels and $+7.9$ for a buffer of 50 pixels). Secondly, we evaluate the tracking performance when we add a random jitter to the crop. Specifically, Table~\ref{tab:jitter_results} shows results for when the crop buffer (as explained previously) has a random value between $0$ and $[25, 50, 100]$. As can be seen, results again drop as the jitter becomes more unstable, with a drop of $4.4$ between the minimum and maximum of the random range. We also see a similar drop between the minimum and maximum for AllTracker of $3.2$ percentage points. These results show that despite the models being particularly sensitive to detection noise, our model still holds its competitive edge over AllTracker.

\begin{figure}[t]
    \centering
    \includegraphics[width=\linewidth]{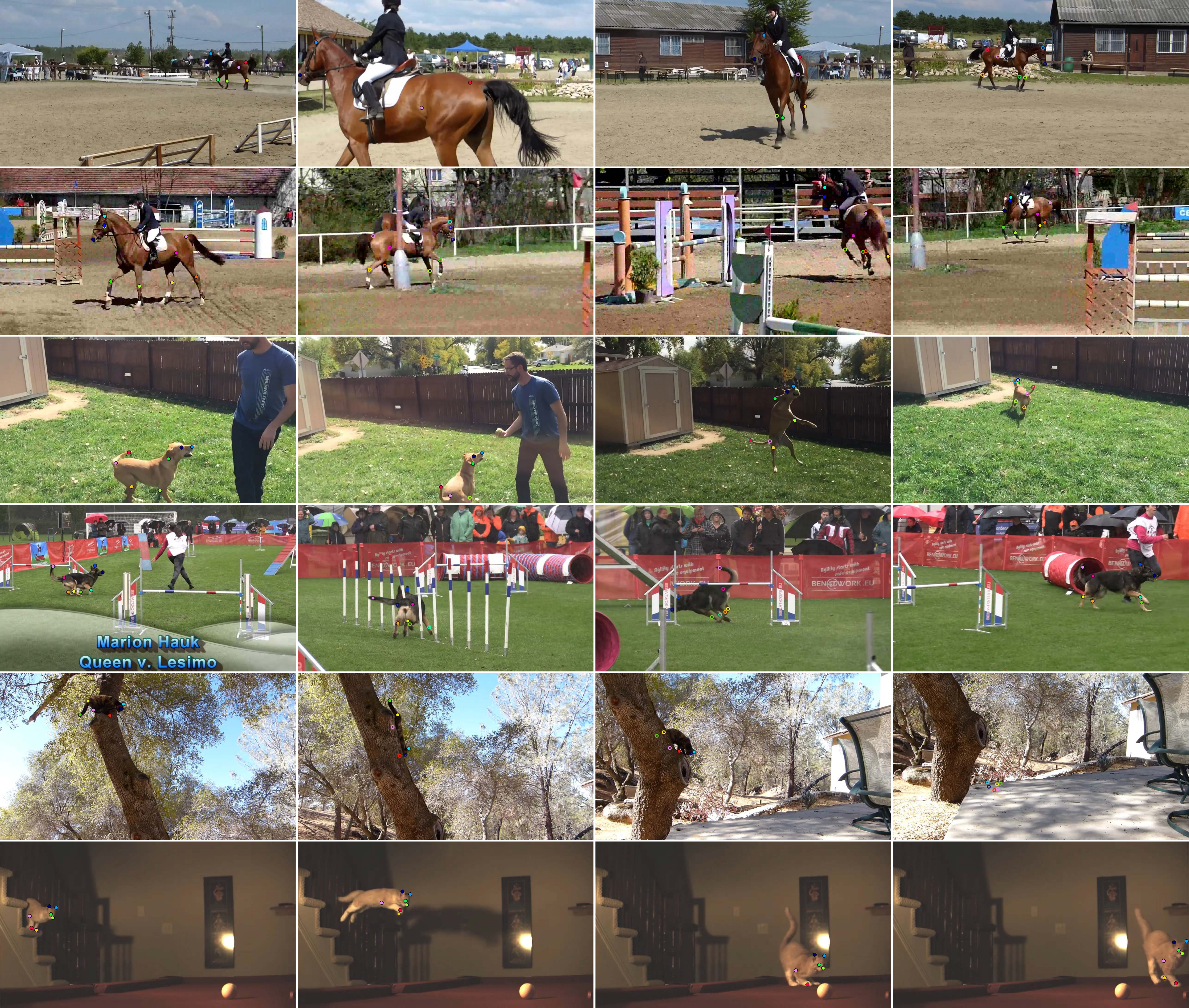}
    \caption{Examples of annotations on the Showground benchmark. Each row is one example with a query frame and three evaluation frames (out of an average of 180 annotated frames per sequence), equally spread across the video. Rows 1-2: SG Horse, Rows 3-4: SG Dog, Rows 5-6: SG Cat. Coloured points represent the ground truth and unfilled points are occluded.}
    \label{fig:supp_showground_annots}
\end{figure}

\begin{figure}[t]
    \centering
    \includegraphics[width=\linewidth]{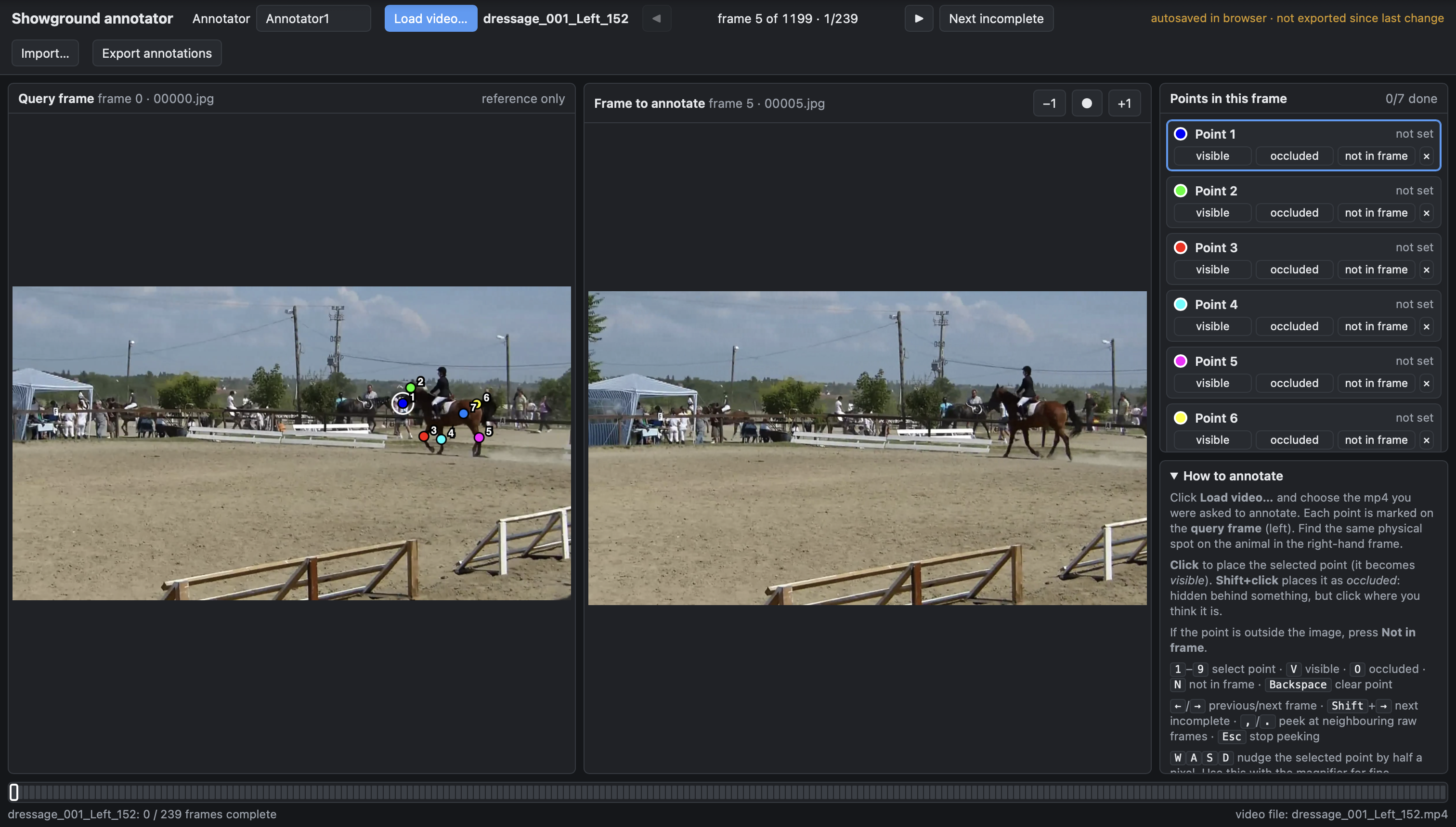}
    \caption{Example of the annotation tool for the Showground benchmark. The user is able to see the query points on the left and the target frame on the right. When placing the point, a magnified circle helps accuracy. Labels for visible, occluded or out-of-view or then found on the right of the screen.}
    \label{fig:showground_annot_tool}
\end{figure}

\begin{table}[t]
\caption{Statistics of Showground's horse, dog and cat benchmarks. Each benchmark consists of 10 evaluation videos. Frame counts per video and points per video are averages. Annotations are every 5th frame. OOV = out of view.}
\label{tab:showground_stats}
\begin{center}
\resizebox{\linewidth}{!}{
\begin{tabular}{l|rrr|rrrr}
\hline
 & \multicolumn{3}{c|}{Frames} & \multicolumn{4}{c}{Points} \\
Name & Total & Avg./video & Avg Annot./video & Avg./video & Visible & Occluded & OOV \\
\hline
Showground Horse & 2108 & 1057 & 212 & 6.8 & 5804 & 7747 & 273  \\
Showground Dog   & 1931 &  971 & 194 & 7.4 & 4955 & 8308 & 1098 \\
Showground Cat   & 1333 &  671 & 134 & 7.3 & 5458 & 2851 & 1458 \\ \hline
Showground All &5372 &900 &180 &7.2 &16217 &18906 &2829\\ 
\hline
\end{tabular}}
\end{center}
\end{table}

\subsection{Showground Annotations}
\label{sec:supp_showground_annots}
Our Showground benchmark is centred around horses, dogs and cats, each with 10 evaluation videos. We present statistics in Table~\ref{tab:showground_stats}. All three benchmarks include long videos and thousands of annotated points. Initial points were first chosen by the authors on the first frame. These were then sent to two annotators, along with an annotation tool seen in Figure~\ref{fig:showground_annot_tool}. The first annotator labelled the location of each query point in every provided frame (where we sampled every 5th frame in the video), marking whether the point is visible, occluded (and therefore in-view) or out-of-view. When occluded, the annotator would roughly locate the point at the right place if possible. For out-of-view, location is automatically set to [-1,-1]. The second annotator then reviewed each annotation, adjusting where errors had been introduced. We present example annotations for a sample of evaluation frames in Figure~\ref{fig:supp_showground_annots}.

\subsection{Synthetic Training Data for Other Animals}
\label{sec:supp_synth_animal_data}
As explained in Section~\ref{sec:other_animal_eval}, we create new training data, alongside the existing VarenPoser dataset for horses, in order to train new variants of our CEFFYL model. We first downloaded publicly available meshes (with CC-BY licenses) from Sketchfab with rigged skeletons. We use 10 breeds over 13 meshes for dogs and 7 coat types over 8 meshes for cats. A collection of reference images were then used to pose the meshes. In order to pose, the bounding box of each animal was detected using RT-DETR~\citep{zhao2024detrs} and RTMPose~\citep{jiang2023rtmpose} trained on AP-10k~\citep{yu2021ap} then predicted the keypoints for each animal. Individual training sequences are then generated by choosing two random poses and interpolating between them (and through a standing pose) over a range of 120 frames. Pointmaps are then generated as done for the VarenPoser dataset in Section~\ref{sec:impl_details}. As dog and cat breeds can differ in shape and size, the canonical pointmaps are defined by a common rest pose noramlised to a [-1,1] cube. Common landmarks on the breeds (e.g. paws, nose tip, etc.) are then averaged and each mesh is aligned with these to standardise the poses.

For the CEFFYL-Dog and CEFFYL-Cat models, 100k training pairs from each generated dataset are used for training (just as in the main CEFFYL training). For the Joint model, we use 33k training pairs from VarenPoser, 33k from our dog data and 33k from our cat data. All code and model checkpoints, including the joint model, are available from the project's page.

\end{document}